\documentclass[10pt,twocolumn,letterpaper]{article}
\usepackage[pagenumbers]{cvpr}

\usepackage{graphicx}
\usepackage{amsmath}
\usepackage{amssymb}
\usepackage{booktabs}
\usepackage{tabularx}
\usepackage{multirow}
\usepackage{adjustbox}
\usepackage{xcolor}
\definecolor{cvprblue}{rgb}{0.21,0.49,0.74}
\usepackage{colortbl}
\definecolor{ourrow}{rgb}{0.90,0.94,0.98}
\usepackage[pagebackref,breaklinks,colorlinks,allcolors=cvprblue]{hyperref}
\usepackage[capitalize]{cleveref}
\crefname{section}{Sec.}{Secs.}
\Crefname{section}{Section}{Sections}
\crefname{table}{Tab.}{Tabs.}
\Crefname{table}{Table}{Tables}

\newcommand{\Lrgb}{\mathcal{L}_{\mathrm{RGB}}}
\newcommand{\Lgeo}{\mathcal{L}_{\mathrm{geo}}}
\newcommand{\Lnat}{\mathcal{L}_{\mathrm{nat}}}
\newcommand{\car}{``car''}
\newcommand{\method}{LoCaR}  %
\newcommand{\Lrad}{\mathcal{L}_{\mathrm{RAD}}}

\makeatletter
\newcommand{\teaserfigure}{\def\@captype{figure}}
\makeatother

\title{Echocabulary: Label-Free Text-Queried Localization in Raw Radar}

\author{Changxu Zhang\textsuperscript{1,2} \quad Zhaoze Wang\textsuperscript{1,2} \quad Yangbin Peng\textsuperscript{1} \quad Tai Fei\textsuperscript{3}\\
Wentong Liao\textsuperscript{4} \quad Claas Tebruegge\textsuperscript{1} \quad Markus Gardill\textsuperscript{2}\\[0.6em]
{\normalsize \textsuperscript{1}HELLA \quad \textsuperscript{2}Brandenburg University of Technology \quad \textsuperscript{3}FH Dortmund \quad \textsuperscript{4}Amazon}\\[0.2em]
{\tt\small changxu.zhang@forvia.com}}

\begin{document}
\twocolumn[{%
\renewcommand\twocolumn[1][]{#1}%
\maketitle
\begin{center}
  \teaserfigure
  \includegraphics[width=\textwidth]{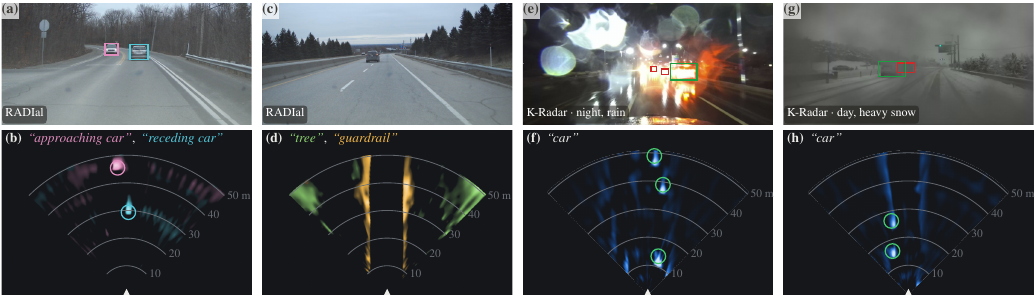}
  \caption{\textbf{Text-queried localization from radar alone.} Top: camera images, shown for reference only. Bottom: radar-only localization maps for the text queries above them. Boxes and circles: ground-truth vehicles.
  (a,\,b)~RADIal: the queries ``approaching car'' (purple) and ``receding car'' (teal) separate two vehicles through radar Doppler.
  (c,\,d)~RADIal: the unlabeled concepts ``tree'' (green) and ``guardrail'' (amber).
  (e--h)~K-Radar: trained on clear days only, \method{} finds every vehicle in night rain and heavy snow, even those its camera teacher misses (boxes in (e,\,g), red if missed, green if found).}
  \label{fig:teaser}
\end{center}

}]

\begin{abstract}
Automotive radar measures range and radial velocity in darkness and adverse weather, yet conventional radar object detection relies on costly annotations for predefined categories.
Transferring open-vocabulary semantics from pretrained vision models offers an alternative, but is hindered by ambiguous correspondence between image pixels and coarse radar cells.
We introduce \method{}, a framework for text-queried localization from raw radar without radar annotations or radar--text training pairs.
During pretraining, LiDAR bridges camera pixels and radar cells, enabling cell-level aggregation of visual teacher features to supervise a dense radar representation.
Geometric and radar-native objectives additionally preserve occupancy and Doppler information.
At inference, a factorized query combines semantic similarity with predicted occupancy and motion probabilities, producing dense range--azimuth localization maps from radar alone.
On RADIal, \method{} achieves 0.85 radar-point AP for the \car{} query, matching the camera teacher evaluated on the radar grid and outperforming a position-and-reflectivity baseline (0.68). It also localizes unlabeled concepts such as vegetation and guardrails.
Radar Doppler further enables motion-qualified queries such as ``approaching car'' and ``receding car'', which a single camera frame cannot resolve.
On K-Radar, \method{} extends to a different 4D radar and generalizes from clear-weather training to rain, sleet and snow, retaining text-queried localization even when the camera teacher fails.
\end{abstract}

\section{Introduction}
\label{sec:intro}

Automotive radar sees through darkness, fog and snow, yet the semantics of what it sees are encoded only implicitly in its returns.
It measures range and radial velocity directly and remains operational where cameras degrade~\cite{sheeny2021radiate,paek2022kradar}, but its returns reveal little about what a reflector is.
Radar object detection therefore commonly relies on supervised learning for predefined categories. Extending these categories requires additional annotations, which are particularly costly because raw radar measurements are difficult for humans to interpret.
Querying radar directly with language would mitigate this bottleneck: a text prompt alone would specify what to localize.

Vision--language learning has made spatially grounded, open-vocabulary perception possible in images~\cite{zhou2022maskclip,barsellotti2025talk2dino} and 3D point clouds~\cite{peng2023openscene,chen2023clip2scene,vobecky2023pop3d}.
However, transferring this capability to radar poses three distinct challenges.
First, coarse angular resolution can place multiple surfaces within a single cell, making spatial correspondence ambiguous. Multipath and specular reflections can also generate apparent returns at locations without corresponding physical objects.
Second, radar returns depend on material, shape and aspect angle rather than on appearance, so a radar cell and the pixels it covers describe the same object through fundamentally different measurements.
Third, no corpus pairs radar with text, and creating one would require describing data that humans can hardly interpret.
Existing radar--language approaches either align entire scenes with language, enabling retrieval and captioning but not localization~\cite{pushkareva2024rslm,mishra2025rlm,hamilton2026weather}, or ground referring expressions in radar point clouds using dedicated language annotations~\cite{guan2025talk2radar}.
Whether radar can learn spatially resolved representations that respond to language, and whether these reflect semantics rather than correlated properties such as reflection strength, motion or road position, has remained open.

We address all three obstacles with \method{} (Localizing Concepts in Automotive Radar), which learns a dense representation $Z$ from raw radar analog-to-digital converter (ADC) samples.
LiDAR resolves the geometric obstacle during training: it places image pixels in radar cells, and each cell learns the mean feature of a frozen DINOv2 teacher~\cite{oquab2024dinov2} over its points, a target that preserves the teacher's response to a text prompt.
The physical obstacle is overcome by the encoder itself, which learns to recover the teacher's semantics from radar signatures alone. Geometric and radar-native objectives meanwhile preserve occupancy and Doppler in $Z$, so that the representation retains what the radar measures beyond its teacher.
Radar pretraining requires neither manually annotated object labels nor text supervision.
At inference, we use Talk2DINO~\cite{barsellotti2025talk2dino} to map a text prompt into the DINOv2 feature space and compare it with every radar cell. A factorized query then modulates this semantic score with the predicted occupancy and motion probabilities.
Radar echoes thus acquire a vocabulary, an \emph{echocabulary} that inherits what the camera sees and adds what only the radar measures.

On RADIal~\cite{rebut2022radial}, the radar-only answer to \car{} matches its camera teacher.
This agreement is driven by learned semantics rather than by motion, typical vehicle location or reflection strength, which merely correlate with vehicles: it finds 92\% of static vehicles and 81\% of vehicles outside the road corridor, and extends to vegetation and guardrails (\cref{fig:teaser}(c,\,d)).
Through its own measurements, the radar goes beyond its teacher. Its Doppler separates approaching from receding vehicles (\cref{fig:teaser}(a,\,b)).
Beyond RADIal, \method{} transfers to the 4D radar of K-Radar~\cite{paek2022kradar}, where a model trained in clear weather keeps localizing vehicles in rain, sleet and snow even when its camera teacher fails (\cref{fig:teaser}(e--h)).

\noindent Our contributions are:
\begin{itemize}
  \item \textbf{Label-free text-queried localization in raw radar.} We introduce \method{}, which turns raw radar into a text-queryable sensor through a cell-level target that preserves the teacher's response to a text prompt, without radar labels or radar--text pairs.
  \item \textbf{A factorized query beyond the teacher.} Composing the inherited semantic score with occupancy and Doppler predicted from radar enables motion-qualified queries that no single camera frame can resolve.
  \item \textbf{Validation across radars and weather.} On RADIal, the query matches its camera teacher and reflects learned semantics rather than motion, position or reflection strength. On K-Radar, it transfers to a different 4D radar and from clear to adverse weather.
  \item \textbf{A general-purpose radar representation.} Pretrained without labels, \method{} also reduces the annotation needed for downstream perception. With 5\% of the labels, a detector built on $Z$ nearly triples the AP of one trained from scratch.
\end{itemize}

\begin{figure*}[t]
  \centering
  \includegraphics[width=\linewidth]{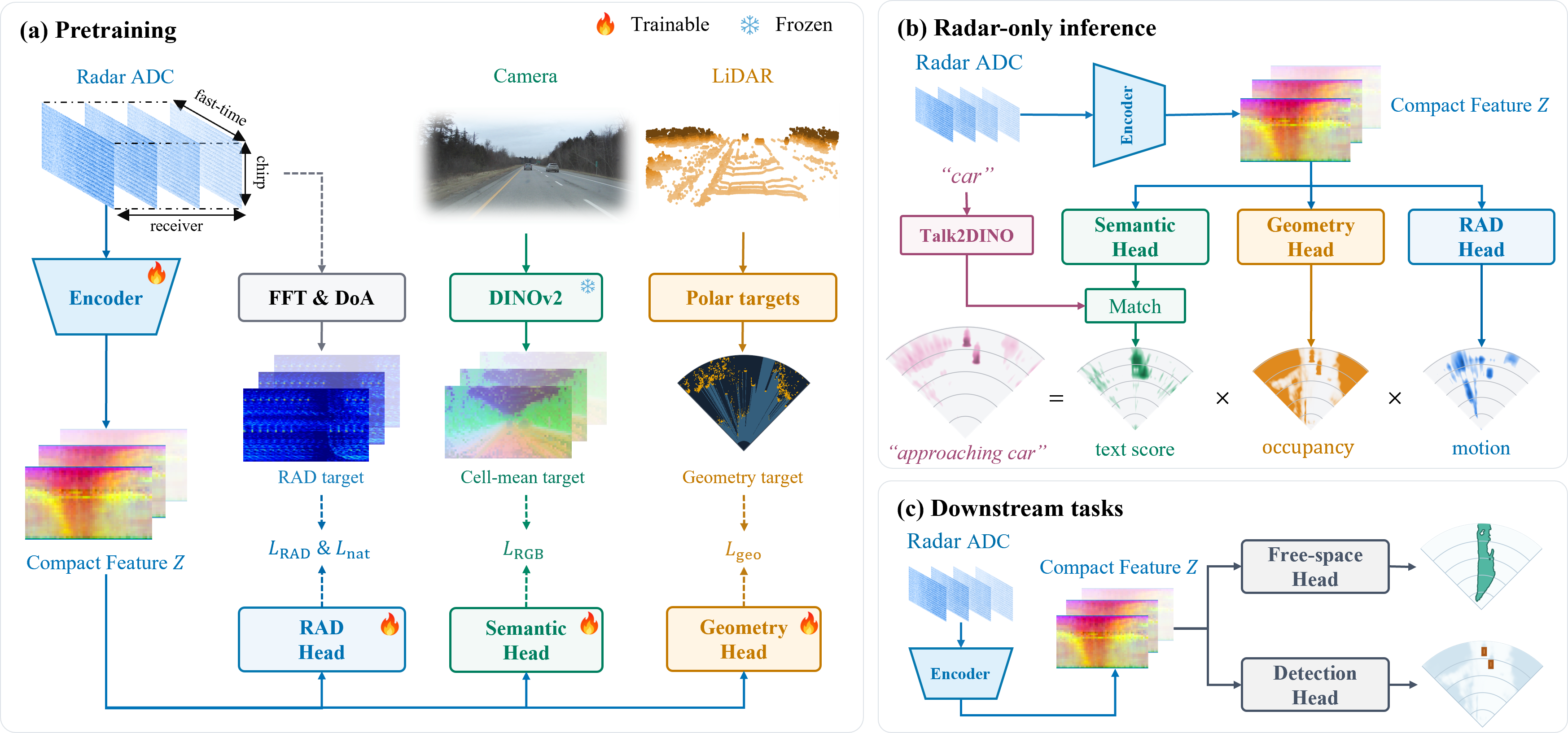}
  \caption{\textbf{\method{} overview.}
  (a)~Pretraining. The encoder compresses a single raw ADC frame into a compact representation $Z$, which serves as input to all prediction heads. Each sensor teaches through a target: DINOv2 features averaged within each radar cell teach \emph{what} the cell contains ($\Lrgb$), LiDAR teaches \emph{where} surfaces are ($\Lgeo$), and the RAD spectrum of the same frame teaches \emph{how} the cell moves ($\Lrad$, with $\Lnat$ predicted by a separate decoder on its azimuth-integrated form).
  (b)~Radar-only inference. A text prompt is matched with the semantic prediction of every cell, and occupancy and Doppler qualify the answer (\cref{eq:score}), here for approaching cars.
  (c)~Downstream detection and free-space segmentation use lightweight heads on $Z$, with the pretrained encoder frozen or fine-tuned.
  }
  \label{fig:method}
\end{figure*}

\section{Related Work}
\label{sec:related}

\paragraph{Radar perception and pretraining.}
Learned radar perception operates on raw ADC samples~\cite{rebut2022radial,giroux2023tfftradnet,yang2023adcnet} or on processed range--azimuth--Doppler tensors~\cite{zhang2021raddet,paek2022kradar}, and large raw-radar models now predict occupancy and semantic segmentation~\cite{huang2025grt}. Radar representations have been pretrained by instance contrast~\cite{decourt2024ricl}, cross-view reconstruction~\cite{zhu2024mvrae}, masked spectral modeling~\cite{zhang2026spectralmae,kim2026radarmae} and radar--vision contrast~\cite{hao2024radical}, and radar detectors have been improved by distillation from LiDAR~\cite{bang2024radardistill} or from a LiDAR--camera teacher~\cite{zhao2024crkd}. These methods transfer features or task supervision, but none yields a representation that can be queried with language. \method{} provides such a representation, which also serves as a strong pretrained backbone for detection.

\paragraph{Language and radar.}
Radar--language models align one radar embedding per scene with image or text embeddings~\cite{pushkareva2024rslm,mishra2025rlm} or decode scene captions from vision-aligned radar features~\cite{hamilton2026weather}. They support retrieval and description but yield no spatial map for an arbitrary prompt. Talk2Radar~\cite{guan2025talk2radar} grounds referring expressions in 4D radar point clouds using dedicated language annotations, and signal--text alignment has also been explored for human sensing~\cite{cao2024mmclip,radarllm2025}. Concurrently, TextRadar~\cite{lai2026textradar} distills CLIP features into indoor occupancy--language fields aggregated from a rotating synthetic-aperture radar. \method{} answers a prompt with a dense range--azimuth map from a single automotive radar frame, qualifies it by the radar's own Doppler, and requires neither radar labels nor language annotations.

\paragraph{Distilling vision--language models into 3D sensors.}
Pixel-to-point distillation is an established recipe for LiDAR pretraining~\cite{sautier2022slidr,liu2023seal,puy2024scalr}, and distilling dense vision--language features~\cite{zhou2022maskclip,barsellotti2025talk2dino} into points, maps or occupancy makes 3D scenes queryable with text~\cite{peng2023openscene,chen2023clip2scene,jatavallabhula2023conceptfusion,kerr2023lerf,vobecky2023pop3d}. These methods presuppose precise pixel--point correspondence and points whose measurements match the appearance the image shows. Radar violates both assumptions: a single cell aggregates several surfaces, and its returns reflect scattering rather than appearance. \method{} bridges image and radar through LiDAR with a cell-level target that makes the radar's text score follow the teacher's mean response in each cell and outperforms a single-point target. Unlike these methods, it distills a purely visual teacher, attaches language only at inference and qualifies each answer by the radar's own Doppler.

\section{Method}
\label{sec:method}

\method{} trains a radar encoder $E_\theta$ that maps a raw ADC frame $x\in\mathbb{C}^{16\times512\times256}$ (receivers $\times$ fast-time samples $\times$ chirps) to a compact representation
\begin{equation}
  Z = E_\theta(x) \in \mathbb{R}^{16\times 32\times 56},
\end{equation}
with 16 channels over 32 range and 56 learned azimuth bins (56\,KiB in fp16, about 290 times smaller than the raw frame). We call each of the $32\times56$ range--azimuth positions a \emph{cell} (about 3.2\,m by $1.6^\circ$) and write $Z_i\in\mathbb{R}^{16}$ for its feature.
During pretraining, lightweight heads on $Z$ predict three kinds of targets (\cref{fig:method}(a)): the radar's own spectra and LiDAR geometry (\cref{sec:objectives}), and the features of a frozen camera teacher, linked to radar cells through LiDAR (\cref{sec:cell_targets}).
The heads for the teacher features and the per-cell Doppler spectrum are MLPs applied to each cell separately, whereas small convolutional decoders upsample $Z$ to predict LiDAR geometry and the azimuth-integrated spectrum.
Since every head reads only $Z$, all that it predicts must pass through this bottleneck and remains available once camera and LiDAR are removed.
At inference, a text prompt is compared with the semantic prediction of every cell and qualified by the predicted occupancy and motion (\cref{fig:method}(b), \cref{sec:query_def}).

\subsection{Radar encoder and compact bottleneck}
Each ADC frame is normalized and transformed into complex-valued range--Doppler spectra using unwindowed range and Doppler DFTs.
A small residual stem processes each receiver's complex spectrum, followed by the hierarchical Swin encoder and learned range--azimuth decoder of T-FFTRadNet~\cite{giroux2023tfftradnet}. Adaptive average pooling and a $1\times1$ convolution then compress the decoder output to $Z$.
Since azimuth resides in the phase across receivers and Doppler-division multiple access (DDMA) introduces transmitter-dependent Doppler shifts, hierarchical attention in the Swin encoder gathers this dispersed evidence as its receptive field grows, and the decoder learns the range--azimuth mapping without an explicit beamformer.
The encoder is trained from scratch, without any supervised checkpoint.

\subsection{Radar-native and geometric objectives}
\label{sec:objectives}
\paragraph{Radar-native spectra.}
Radar measures Doppler directly, which neither a single camera frame nor a LiDAR scan provides.
However, supervision from camera and LiDAR alone may not sufficiently preserve radar-specific motion information in $Z$.
To retain this information, $\Lrad$ trains an MLP applied to each cell $Z_i$ to predict the Doppler distribution and energy of the range--azimuth--Doppler (RAD) spectrum, which is beamformed for training only.
By predicting these targets independently from each cell feature $Z_i$, the head encourages spatially resolved Doppler information to be retained alongside semantic information in $Z$.
Unlike a single velocity estimate, a Doppler distribution preserves information about mixed motions within a cell and provides motion probabilities that can be combined with semantic similarity scores.
In contrast, the complementary objective $\Lnat$ operates on the azimuth-integrated spectrum, retaining spectral information from weak returns that may not be distinguishable in individual range--azimuth cells.

\paragraph{LiDAR geometry.}
LiDAR supplies more precise spatial geometry than radar, particularly in azimuth.
$\Lgeo$ trains a geometry head to predict polar occupancy and the range of the nearest hit per height layer, both computed directly from the synchronized scan.
Cells not observed by LiDAR, including those occluded by nearer surfaces, are excluded from the loss rather than treated as free space, since the absence of a return does not imply that a cell is empty.
Unlike image semantics, geometry is directly observable, so these targets need no learned LiDAR encoder. They also keep a fixed physical meaning, which lets the query use the predicted occupancy as a probability at inference.

\subsection{Cell-level visual objective}
\label{sec:cell_targets}
\paragraph{LiDAR bridge.}
\label{sec:bridge}
Associating image features with radar cells is ambiguous from calibration alone: a pixel constrains only a viewing ray, which crosses many range--azimuth cells, and without depth the observed surface cannot be located along that ray.
LiDAR resolves this geometric obstacle with metric 3D points, which we use as a bridge: a point $p$ projects to image coordinates $u_p$ through the camera calibration and falls into radar-grid coordinates $q_p$ through its range and azimuth.
A correspondence is valid if the point lies inside both the image and the grid and is visible to the camera.
Since LiDAR and camera view the scene from different positions, visibility is tested with a coarse z-buffer over the projected points, which prevents an occluded point from inheriting the feature of its occluder.
The bridge also defines the support of the visual objective.
Only cells with at least one valid LiDAR point receive a teacher target, formed from their valid points. Consequently, radar returns arising from multipath reflections in cells without valid LiDAR--camera correspondences receive no semantic supervision.

\paragraph{Cell-level target.}
A radar cell may contain multiple valid LiDAR points from different surfaces. The central design choice is thus how to aggregate their visual features into a single cell-level semantic training target.
The pointwise cosine objective provides a principled motivation for using the normalized mean teacher feature as the cell-level target.

Let $\mathcal{P}_i$ be the valid points of a sampled cell $i$, with $n_i=|\mathcal{P}_i|$, and let $t_p$ be the L2-normalized feature of a frozen DINOv2 teacher~\cite{oquab2024dinov2,darcet2024registers} at the image position $u_p$ of point $p$.
The semantic head, which is a small MLP $\varphi$, maps $Z_i$ to a prediction $\hat f_i=\varphi(Z_i)$ in the teacher feature space.
We write the mean target feature as $m_i=\frac{1}{n_i}\sum_{p\in\mathcal{P}_i}t_p=R_i\bar t_i$, with unit direction $\bar t_i$ and magnitude $R_i=\|m_i\|\in[0,1]$, which equals 1 when all points agree and decreases as the cell mixes surfaces.
Let $\ell(a,b)=1-\cos(a,b)$ denote the cosine loss, with $\cos(a,b)=a^\top b/(\|a\|\,\|b\|)$.
Since $\ell$ is affine in each unit vector $t_p$, supervising $\hat f_i$ with every point of the cell yields a loss that depends on the points only through $m_i$ and decomposes exactly into two terms:
\begin{equation}
  \sum_{p\in\mathcal{P}_i}\ell(\hat f_i,t_p)
  = \underbrace{n_i(1-R_i)}_{\text{dispersion}} \;+\; n_iR_i\,\underbrace{\ell(\hat f_i,\bar t_i)}_{\text{alignment}}.
  \label{eq:cell_identity}
\end{equation}
The dispersion term is independent of $\hat f_i$, while the alignment term is minimized when $\hat f_i$ aligns with $\bar t_i$.
We therefore use $\bar t_i$ as the cell-level target and optimize an equally weighted cosine loss over the set $\mathcal{K}$ of sampled cells:
\begin{equation}
  \Lrgb = \frac{1}{|\mathcal{K}|}\sum_{i\in\mathcal{K}} \ell(\hat f_i, \bar t_i),
\end{equation}
which is precisely the target that lets the radar inherit the teacher's answer to a text prompt (\cref{sec:query_def}).
A target taken at a single point, such as the nearest one, is only a one-sample estimate of $m_i$: it injects the dispersion of the cell as noise and favors the surface closest to the camera.

\paragraph{Full objective.}
Pretraining jointly minimizes the radar-native, geometric and visual objectives,
\begin{equation}
  \mathcal{L} = \Lnat + \Lgeo + \lambda_{\mathrm{RAD}}\Lrad + \lambda_{\mathrm{RGB}}\Lrgb,
\end{equation}
with $\lambda_{\mathrm{RAD}}=0.3$ and $\lambda_{\mathrm{RGB}}=0.1$.
All training targets are derived from sensor measurements, and text is introduced only at inference. Thus, radar pretraining requires neither manually annotated object labels nor radar--text training pairs.

\subsection{Factorized text queries at inference}
\label{sec:query_def}
At inference, camera and LiDAR are removed, and localization relies on radar alone.
A frozen CLIP text encoder~\cite{radford2021clip} embeds a prompt $c$, and the frozen Talk2DINO projection~\cite{barsellotti2025talk2dino} maps the resulting text embedding into the DINOv2 visual feature space, yielding a unit vector $w_c$.
Since the semantic head predicts features in this space, the prompt is compared directly with every cell of $Z$,
\begin{equation}
  s_c(i) = \cos(\hat f_i, w_c),
  \label{eq:text_score}
\end{equation}
although the radar never saw text during training.

\paragraph{Why language transfers.}
The semantic head is trained to predict image-derived teacher features from radar measurements, enabling text queries without image input at inference.
The teacher's response at a point $p$ is $t_p^\top w_c$, which is linear in $t_p$, so its average over cell $i$ depends only on the cell mean:
\begin{equation}
  \frac{1}{n_i}\sum_{p\in\mathcal{P}_i} t_p^\top w_c \;=\; m_i^\top w_c \;=\; R_i\,\cos(\bar t_i,w_c).
  \label{eq:query_link}
\end{equation}
When the radar-predicted feature approximates the cell-mean teacher direction, its score $s_c(i)$ approximates the teacher's average score within the cell divided by $R_i$, for $R_i>0$.
The cell-mean target thus enables language-grounded responses through radar-only feature prediction.
In a mixed cell, the score follows the direction of the cell mean rather than the fraction of points on the concept.

\paragraph{Factorized score.}
The semantic similarity score $s_c(i)$ in \cref{eq:text_score} measures how closely the radar-predicted feature of a cell matches the text query.
However, this score is also defined for empty cells and contains no radial velocity information.
We therefore combine semantic similarity with predicted occupancy and Doppler probabilities, supervised by camera, LiDAR, and radar measurements, respectively.
For a text prompt $c$ and an optional set $V$ of radial velocities, we define the cell-wise score as a product of three factors:
\begin{equation}
  S_{c,V}(i) = \underbrace{\frac{1+s_c(i)}{2}}_{\text{camera}}\; \underbrace{p_{\mathrm{occ}}(i)^{\alpha}}_{\text{LiDAR}}\; \underbrace{P_i(V)^{\beta}}_{\text{radar}}.
  \label{eq:score}
\end{equation}
The rescaled text score states \emph{what} a cell contains.
The occupancy probability $p_{\mathrm{occ}}$ of the geometry head estimates \emph{whether} a cell is occupied.
The motion factor is the probability $P_i(V)=\sum_{b:\,v_b\in V}\pi_{i,b}$ that the radial velocity of the cell lies in $V$, summed from the Doppler distribution $\pi_i$ of the RAD head, and $P_i\equiv1$ without a motion qualifier.
The product acts as a soft conjunction, and the exponents $\alpha=0.1$ and $\beta=0.5$, chosen once on training frames, set the strength of the last two factors.
Since all three factors are predicted from $Z$, semantic queries can be combined with different radial-velocity constraints at inference without retraining.
A query for approaching cars combines \car{} with $V=\{v<0\}$: the category comes from the camera teacher and the motion from the radar's own measurement, so neither sensor alone could answer it (\cref{tab:motion}).

\section{Experiments}
\label{sec:experiments}

\subsection{Setup}
\label{sec:setup}
\paragraph{Data.}
We use RADIal~\cite{rebut2022radial}, which provides raw ADC from a 192-virtual-antenna radar together with camera images and 16-layer LiDAR scans. Pretraining uses 21{,}619 synchronized frames from 88 recordings, split by GPS route group into 17{,}275 training and 4{,}344 validation frames, and no labels are used. The eight recordings of the official validation and test splits are excluded from pretraining.
All results are reported on the official test split (1{,}035 frames). RADIal covers a single radar in clear daytime conditions. To test transfer beyond both, we further use K-Radar~\cite{paek2022kradar}, whose 4D radar data is provided as processed range--azimuth--Doppler--elevation (RADE) tensors rather than raw ADC and whose sequences cover urban roads and highways by day and night, in clear weather, fog, rain, sleet and snow. We pretrain only on clear daytime sequences, where the camera teacher is reliable, and evaluate on held-out sequences in all conditions (\cref{sec:kradar}).

\paragraph{Implementation.}
All variants share the encoder, the $Z$ budget and a 20-epoch schedule (optimization details in Appendix~\ref{sec:supp_impl}), and one pretraining run takes 3\,h on a single RTX 5090. The teacher is a frozen DINOv2 ViT-B/14 with registers, whose features are cached once. \method{} is trained with five seeds and every other variant with three.

\paragraph{Metrics.}
RADIal annotates a single object class, so all quantitative results concern vehicles. We report results over 5--50\,m, which contains half of the labeled test vehicles and is the harder range, since only 4\% of radar points lie on vehicles against 21\% at 50--80\,m, where vehicles dominate the strong returns. Over 5--80\,m, \method{} keeps the highest object recall and object AP (Appendix~\ref{sec:supp_range}).
\emph{Radar-point AP} evaluates the ability to distinguish vehicle-associated radar returns from other reflectors. It ranks the radar points that RADIal provides from constant false alarm rate (CFAR) detection by the semantic score $s_c$ of their cell, and counts a point as positive if it lies within 2.5\,m of a labeled vehicle position. AP is computed over the points of all test frames. 
\emph{Object recall} at one false positive per frame and \emph{object AP} take local maxima of the factorized score (\cref{eq:score}, without the motion factor) over $9\times9$ cells and match them one-to-one to vehicles within 3\,m, so they measure whether the map localizes each vehicle as a single peak.

\paragraph{Language-free baselines.}
To assess whether \method{} captures semantic information beyond simple statistical correlations, which networks readily exploit~\cite{geirhos2020shortcut}, we compare it against language-free baselines. On RADIal, vehicles reflect strongly, drive in a road corridor and are mostly moving, and each baseline exploits some of these properties without semantic features.
\emph{Reflectivity} scores each cell by the maximum log power of its CFAR radar points, smoothed with a Gaussian of 2 cells.
The \emph{position prior} scores each cell by how often it contained a vehicle in the dataset labels, and \emph{prior$\times$reflectivity} combines the two by rank product.
\emph{Objectness} is the probability of an above-ground LiDAR return, predicted from $Z$ of a model pretrained without the camera.
The \emph{point classifier}, trained with vehicle labels, is a gradient-boosted classifier that scores each radar point from nine non-semantic features such as power, radial velocity, position and local density (Appendix~\ref{sec:supp_classifier}).

\paragraph{Text-query baselines.}
These baselines evaluate whether cell-level correspondence is necessary and whether vocabulary supervision adds to direct feature alignment. Each keeps the remaining losses of \method{}.
The \emph{RSLM-style} baseline follows radar--language models~\cite{pushkareva2024rslm,mishra2025rlm} and aligns the average of $\varphi$ over all cells of $Z$ with the mean teacher feature of the frame, so the radar receives no spatial correspondence.
\emph{Nearest-point target} replaces the cell mean by the teacher feature of the cell's point closest to the camera.
\emph{Hard vocabulary labels} add the objective of 3D distillation methods such as CLIP2Scene~\cite{chen2023clip2scene}, a cross-entropy between each cell's posterior over 21 class names, which exclude car, vehicle and automobile, and the teacher's most similar name. The \emph{vocabulary posterior} variant matches the teacher's full posterior instead~\cite{hinton2015distilling}.
\emph{Shuffled pairing}, a negative control, cyclically permutes the semantic targets among sampled cells within each frame, which breaks the correspondence while preserving the target distribution.

\paragraph{Reference methods.}
The \emph{teacher} scores the image feature of every LiDAR point with the prompt and places the scores on the radar grid, using camera and LiDAR at test time. The \emph{supervised readout} is a linear classifier on $Z$, trained with vehicle labels at the radar points.

\subsection{Main results}
\label{sec:main}

\begin{table}[t]
  \centering
  \small
  \setlength{\tabcolsep}{4pt}
  \newcommand{\sd}[1]{{\scriptsize$\pm$#1}}
  \begin{adjustbox}{max width=\columnwidth}
  \begin{tabular}{lccc}
    \toprule
    Method & Point AP & Object recall & Object AP \\
    \midrule
    \multicolumn{4}{l}{\emph{Language-free baselines}} \\
    Reflectivity & 0.07 & 0.15 & 0.08 \\
    Objectness & 0.20\sd{0.01} & 0.73\sd{0.03} & 0.55\sd{0.02} \\
    Position prior$^\ast$ & 0.55 & 0.04 & 0.00 \\
    Prior$\times$reflectivity$^\ast$ & 0.68 & 0.87 & 0.68 \\
    Point classifier$^\ast$ & 0.82 & -- & -- \\
    \midrule
    \multicolumn{4}{l}{\emph{Text query, radar only}} \\
    Shuffled pairing & 0.21\sd{0.03} & 0.04\sd{0.01} & 0.03\sd{0.00} \\
    RSLM-style & 0.49\sd{0.11} & 0.29\sd{0.37} & 0.17\sd{0.21} \\
    \rowcolor{ourrow}\textbf{\method{}} & \textbf{0.85}\sd{0.04} & \textbf{0.96}\sd{0.01} & \textbf{0.84}\sd{0.03} \\
    \quad nearest-point target & $-$0.02\sd{0.02} & $-$0.01\sd{0.01} & $-$0.03\sd{0.01} \\
    \quad + vocab.\ posterior & $+$0.00\sd{0.05} & $-$0.01\sd{0.02} & $-$0.02\sd{0.05} \\
    \quad + hard labels & $+$0.01\sd{0.04} & $-$0.01\sd{0.03} & $-$0.03\sd{0.04} \\
    \midrule
    \multicolumn{4}{l}{\emph{References}} \\
    Supervised readout$^\ast$ & 0.85\sd{0.04} & 0.62\sd{0.13} & 0.39\sd{0.14} \\
    Teacher$^\dagger$ & 0.85 & 0.98 & 0.78 \\
    \bottomrule
  \end{tabular}
  \end{adjustbox}
  \caption{\textbf{Localizing \car{} from radar alone}, test split, 5--50\,m. Mean$\pm$std over five (\method{}) or three seeds. Bold: best value, references excluded. $^\ast$Uses vehicle labels. $^\dagger$Uses camera and LiDAR at test time. Indented rows: change relative to \method{}.}
  \label{tab:main}
\end{table}

\Cref{tab:main} compares the per-cell scores of \method{} for the prompt \car{} with language-free and text-query baselines and with references that use labels or other sensors.

\textbf{Language-free baselines.} \method{} separates vehicles from other strong reflectors with a radar-point AP of 0.85, against 0.07 for reflectivity and 0.68 for prior$\times$reflectivity. In object recall and object AP, it exceeds the strongest language-free baseline, prior$\times$reflectivity, by 0.09 and 0.16 (0.96 vs.\ 0.87 and 0.84 vs.\ 0.68).
The point classifier, trained with vehicle labels, reaches a similar level (0.82), because most RADIal vehicles are moving and drive in the road corridor, and \method{} matches it without any label. 
Although the objectness baseline achieves 0.55 object AP by identifying occupied regions, its radar-point AP remains low (0.20), compared with 0.85 for \method{}. This gap indicates that geometric occupancy alone provides limited discrimination between vehicles and other reflectors.

\textbf{Text-query baselines.} Aligning one radar embedding per frame with the image, as radar--language models do~\cite{pushkareva2024rslm,mishra2025rlm}, does not reliably localize vehicles (0.29$\pm$0.37 object recall), and shuffled pairing removes the capability (0.04). Adding a vocabulary objective, soft or hard, changes no metric by more than 0.03, well within the seed variation. Replacing the cell mean by the nearest point lowers every metric in every seed, and approaching-car object AP by 0.07, consistent with the dispersion that a single point injects (\cref{eq:cell_identity}).
These results highlight the importance of LiDAR-guided, cell-level spatial correspondence for learning text-queryable radar representations, while explicit vocabulary-based supervision provides no measurable additional benefit in our experiments.

\textbf{Reference methods.} Read out through LiDAR, the camera teacher reaches the same point AP as the radar (0.85), so the radar inherits its ability to separate vehicles from other reflectors. In object AP, which rewards a single peak per vehicle, the radar's dense map scores above the teacher's sparse point responses (0.84 vs.\ 0.78), since LiDAR points can split or miss vehicle peaks. 
Despite using no vehicle labels, the text-query readout achieves substantially higher object recall than the supervised readout (0.96 vs.\ 0.62), while matching its radar-point AP.

\subsection{Evidence of learned semantics}
\label{sec:shortcut}

\begin{table}[t]
  \centering
  \small
  \setlength{\tabcolsep}{4pt}
  \begin{tabular}{@{}lccccc@{}}
    \toprule
    & \multicolumn{2}{c}{Object recall} & \multicolumn{3}{c}{Point AP} \\
    \cmidrule(lr){2-3}\cmidrule(l){4-6}
    & Prior$\times$ & & Point & Prior$\times$ & \\
    Vehicles & refl. & \method{} & classifier & refl. & \method{} \\
    \midrule
    Static & 0.48 & \textbf{0.92} & 0.05 & 0.10 & \textbf{0.33} \\
    Moving & 0.92 & \textbf{0.96} & \textbf{0.90} & 0.73 & 0.85 \\
    Inside corridor & 0.95 & \textbf{0.97} & 0.86 & 0.76 & \textbf{0.87} \\
    Outside corridor & 0.00 & \textbf{0.81} & 0.15 & 0.01 & \textbf{0.18} \\
    Weak reflector & 0.81 & \textbf{0.90} & 0.55 & 0.35 & \textbf{0.56} \\
    Strong reflector & 0.84 & \textbf{0.97} & \textbf{0.69} & 0.49 & \textbf{0.69} \\
    \bottomrule
  \end{tabular}
  \caption{\textbf{Localizing \car{} by vehicle group}, test split, 5--50\,m. Static: ego-compensated radial velocity below 1\,m/s. Corridor: area covering 80\% of vehicles in the position prior. Weak and strong reflectors: lowest and highest tertile of reflection strength. Bold: best value.}
  \label{tab:strata}
\end{table}

On RADIal, vehicles are mostly moving, drive in the road corridor and reflect strongly, and the language-free baselines of \cref{tab:main} localize them through these properties alone. \Cref{tab:strata} therefore evaluates the query on the vehicles where each of these properties fails. \textbf{Motion.} The point classifier relies on motion: on static vehicles, its point AP drops from 0.90 to 0.05. \method{} finds static vehicles almost as well as moving ones (recall 0.92 vs.\ 0.96), nearly twice as often as prior$\times$reflectivity (0.48).
\textbf{Position.} Outside the road corridor, prior$\times$reflectivity finds no vehicle, while \method{} finds 81\%.
\textbf{Reflection strength.} \method{} exceeds prior$\times$reflectivity on weak and strong reflectors alike (recall 0.90 vs.\ 0.81 and 0.97 vs.\ 0.84), so it does not merely pick the strongest returns.
Taken together, these results suggest that \method{} captures semantic information beyond motion, position and reflectivity.

\subsection{Synonyms and other concepts}
\label{sec:prompts}

\begin{figure}[t]
  \centering
  \includegraphics[width=\linewidth]{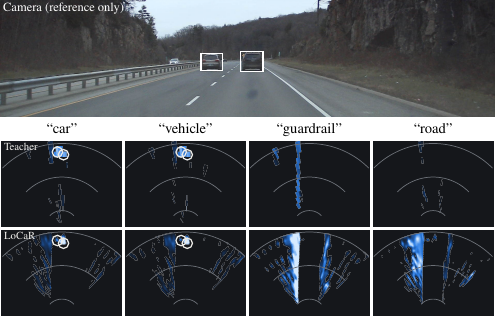}
  \caption{\textbf{Localizing different prompts from radar alone}, 0--50\,m. Top: camera image, for reference only. Middle: response of the camera teacher, defined only at LiDAR points. Bottom: radar-only map of \method{}. Boxes and circles: ground-truth vehicles.}
  \label{fig:prompts}
\end{figure}

\begin{table}[t]
  \centering
  \small
  \setlength{\tabcolsep}{3pt}
  \newcommand{\sd}[1]{{\scriptsize$\pm$#1}}
  \begin{adjustbox}{max width=\columnwidth}
  \begin{tabular}{@{}lcccccc@{}}
    \toprule
    Prompt & Chance & Refl. & Prior & Shuffled & \method{} & Teacher$^\dagger$ \\
    \midrule
    \car{} & 0.06 & 0.09 & 0.65 & 0.23\sd{0.03} & \textbf{0.82}\sd{0.04} & 0.95 \\
    ``tree'' & 0.47 & 0.40 & 0.73 & 0.77\sd{0.00} & \textbf{0.86}\sd{0.01} & 0.84 \\
    ``guardrail'' & 0.29 & 0.42 & 0.47 & 0.44\sd{0.03} & \textbf{0.54}\sd{0.02} & 0.60 \\
    ``road'' & 0.03 & 0.02 & \textbf{0.49} & 0.03\sd{0.00} & 0.06\sd{0.00} & 0.04 \\
    ``terrain'' & 0.09 & 0.07 & \textbf{0.17} & 0.08\sd{0.00} & 0.07\sd{0.00} & 0.07 \\
    \bottomrule
  \end{tabular}
  \end{adjustbox}
  \caption{\textbf{Querying other concepts}, radar-point AP on test pseudo labels, 5--50\,m. Bold: best value, teacher excluded. $^\dagger$Camera and LiDAR, same image as the labels.}
  \label{tab:concepts}
\end{table}

Synonyms of \car{} reach 0.82 (``vehicle''), 0.83 (``automobile'') and 0.77 (``sedan'') radar-point AP, within 0.05 of the teacher (\cref{fig:prompts}).
For concepts that RADIal does not annotate, we transfer pseudo labels of an independent segmentation model (Mask2Former~\cite{cheng2022mask2former} on Mapillary Vistas~\cite{neuhold2017mapillary}) to radar points through LiDAR. Their \car{} labels match the RADIal annotations at 0.93 precision and 0.90 recall.
\method{} localizes vegetation and guardrails better than reflectivity, position priors or shuffled pairing, and vegetation even better than its teacher (\cref{tab:concepts}). Ground surfaces are missed by both radar and teacher. People, poles and traffic signs reach 0.25--0.33 AP with the teacher but stay below 0.05 with the radar.

\subsection{Query factors and motion}
\label{sec:motion}
A single camera image cannot tell an approaching car from a receding one, so the teacher cannot answer a query for approaching cars. With \cref{eq:score}, the radar answers it from its own Doppler distribution.
We evaluate this query on tracked vehicles: those with a range rate of at most $-2$\,m/s are positives, all other tracked vehicles are negatives, and untracked vehicles are ignored. Range rates come from annotated LiDAR vehicle positions tracked over up to five frames and serve only for evaluation.
\begin{table}[t]
  \centering
  \small
  \setlength{\tabcolsep}{4pt}
  \newcommand{\sd}[1]{{\scriptsize$\pm$#1}}
  \begin{adjustbox}{max width=\columnwidth}
  \begin{tabular}{ccccc}
    \toprule
    \multicolumn{3}{c}{Factors of the score} & \multicolumn{2}{c}{Object AP} \\
    \cmidrule(lr){1-3}\cmidrule(lr){4-5}
    Semantics & Occupancy & Motion & & approaching \\
    (camera) & (LiDAR) & (radar) & \car{} & car \\
    \midrule
    \checkmark & & & 0.73\sd{0.06} & 0.15\sd{0.02} \\
    \checkmark & \checkmark & & \textbf{0.84}\sd{0.03} & 0.17\sd{0.02} \\
    \checkmark & & \checkmark & -- & 0.38\sd{0.07} \\
    & \checkmark & \checkmark & -- & 0.06\sd{0.02} \\
    \checkmark & \checkmark & \checkmark & -- & \textbf{0.42}\sd{0.06} \\
    \bottomrule
  \end{tabular}
  \end{adjustbox}
  \caption{\textbf{Ablation of the query factors.} Object AP for \car{} and approaching cars, test split, 5--50\,m, mean$\pm$std over five seeds, $V=\{v<0\}$. Each row keeps or drops terms of \cref{eq:score}, all of which are predicted from radar alone at inference. Camera, LiDAR and radar in parentheses name only the sensor that supervises each term during training. --: \car{} carries no motion constraint.}
  \label{tab:motion}
\end{table}

\Cref{tab:motion} ablates the three query factors. Occupancy, supervised by LiDAR, raises car object AP from 0.73 to 0.84 by suppressing responses in empty space. 
Incorporating radar-derived Doppler information more than doubles the object AP for approaching cars, from 0.17 to 0.42. 
Without the semantic factor, occupancy and Doppler alone achieve only 0.06 object AP, indicating that motion and occupancy are insufficient for identifying approaching cars.
\subsection{Transfer to a 4D radar and adverse weather}
\label{sec:kradar}
To evaluate the applicability of \method{} to a different radar sensor, we adapt its input stem and backbone to the processed RADE tensors of K-Radar and pretrain a separate model using the same objectives (Appendix~\ref{sec:supp_kradar}). The query omits the motion factor, since the Doppler of this sensor aliases beyond $\pm1.93$\,m/s.
On clear highways, the radar-only query matches its camera teacher (0.42 vs.\ 0.40 object AP) and far exceeds the language-free baselines (at most 0.13), while shuffled pairing again removes the capability (0.02). The concept is thus learned from correspondence on this sensor as well.
Adverse weather degrades the radar far less than its camera teacher: trained on clear days only and kept at its clear-day operating point, the query retains on average 75\% of its clear-day hit rate in rain, sleet and snow, against 31\% for the teacher on the same frames (\cref{fig:teaser}(e--h)). In highway sleet, the teacher finds no vehicle while the radar finds 81\%.
\subsection{Transfer to downstream tasks}
\label{sec:detection}

\begin{figure}[t]
  \centering
  \includegraphics[width=\linewidth]{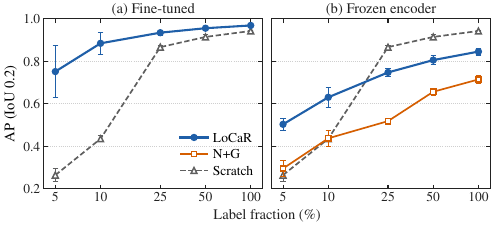}
  \caption{\textbf{Label efficiency of detection from $Z$}, test split, mean$\pm$std over three seeds. N+G: pretrained without the camera.}
  \label{fig:labeleff}
\end{figure}

\begin{table}[t]
  \centering
  \small
  \setlength{\tabcolsep}{1.4pt}
  \begin{adjustbox}{max width=\columnwidth}
  \begin{tabular*}{\linewidth}{@{\extracolsep{\fill}}lrrrrrr@{}}
    \toprule
    & \multicolumn{3}{c}{Detection (\%)} & \multicolumn{2}{c}{Error (m / $^\circ$)} & Free sp. \\
    \cmidrule(lr){2-4}\cmidrule(lr){5-6}\cmidrule(lr){7-7}
    Method (input) & AP & AR & F1 & Range & Angle & mIoU \\
    \midrule
    FFTRadNet~\cite{rebut2022radial} (RD) & \textbf{96.8} & 82.2 & \textbf{88.9} & \textbf{0.11} & 0.17 & 74.0 \\
    T-FFTRadNet~\cite{giroux2023tfftradnet} (ADC) & 88.2 & 86.7 & 87.4 & 0.16 & 0.13 & 79.6 \\
    Scratch (ADC) & 84.4 & 81.8 & 83.1 & 0.17 & 0.13 & 77.3 \\
    \method{}, fine-tuned (ADC) & 88.2 & \textbf{87.1} & 87.7 & 0.17 & \textbf{0.12} & \textbf{80.7} \\
    \bottomrule
  \end{tabular*}
  \end{adjustbox}
  \caption{\textbf{Detection (IoU 0.5) and free-space segmentation}, official test protocol. Free space over 0--50\,m, mean of three seeds.}
  \label{tab:detection}
\end{table}

As a general-purpose representation, $Z$ also supports a vehicle detector and a free-space head that read only $Z$ (\cref{fig:method}(c)). With 5\% of the labels, the fine-tuned detector reaches 0.75 AP against 0.27 from scratch, and a 19k-parameter head on the frozen $Z$ reaches 0.50 (\cref{fig:labeleff}). With the encoder frozen, camera supervision adds 0.13--0.23 AP over pretraining without the camera (N+G) at every label fraction. With all labels (\cref{tab:detection}), the fine-tuned detector matches T-FFTRadNet (F1 87.7 vs.\ 87.4) and exceeds training from scratch (83.1), and the free-space head surpasses both published models (80.7 vs.\ 79.6 and 74.0 mIoU).

\subsection{Limitations}
\label{sec:limitations}
\method{} distills semantics at the level of radar cells, and this choice bounds what the radar can resolve. At long range, a cell spans several surfaces and its target follows their mean, so people, poles and traffic signs are lost although the teacher localizes them (\cref{sec:prompts}). The representation also collapses elevation, so an elevated sign shares its cell with what lies below it.
The semantics are those of the teacher. The radar inherits its concepts and its errors, such as its failure on ground surfaces, and text can address only distinctions that the teacher's feature space contains, so radar-specific properties such as material remain out of reach. Since targets exist only on surfaces that camera, LiDAR and radar observe together, the query also weakens where this support is absent, for example beyond the camera's field of view (Appendix~\ref{sec:supp_outside}).
The factorized query multiplies independently predicted factors with exponents shared by all prompts, and its motion factor measures radial velocity in a single frame, so it cannot separate a crossing vehicle from a parked one. Representations that keep elevation and integrate several frames are the natural next steps.

\section{Conclusion}
\label{sec:conclusion}
\method{} turns raw radar into a text-queryable sensor without radar annotations or radar--text training pairs.
Through a cell-level target bridged by LiDAR, the radar matches its camera teacher on \car{} through learned semantics rather than motion, position or reflection strength, carries the concept to synonyms and to large structures such as guardrails and vegetation, and answers motion-qualified queries such as ``approaching car'', which no single camera frame can resolve. As a pretrained backbone, $Z$ also nearly triples detection AP on RADIal over training from scratch with 5\% of the labels.
On K-Radar, \method{} transfers to another radar sensor and retains far more of its clear-day performance in rain, sleet and snow than its teacher.
Text-queried perception thus need not be bound to appearance, since a sensor that cannot see what an object looks like can learn what it is through correspondence with one that can.

\section*{LLM Usage Statement}
The authors prepared the initial manuscript drafts and conducted the experiments. Anthropic's Claude was used to obtain reviewer-style feedback on the manuscript, to assist with language polishing and refinement of author-written text, including the related work section, and to edit and refine author-developed code. All LLM-generated feedback and suggestions were critically evaluated by the authors, who retained full responsibility for the scientific content, implementation, and conclusions of the work.

{
    \small
    \bibliographystyle{ieeenat_fullname}
    \bibliography{refs}
}

\clearpage
\maketitlesupplementary
\appendix
\setcounter{figure}{0}
\setcounter{table}{0}
\renewcommand{\thetable}{S\arabic{table}}
\renewcommand{\thefigure}{S\arabic{figure}}
\newcommand{\sd}[1]{{\scriptsize$\pm$#1}}
\renewcommand{\dbltopfraction}{0.85}

\section{Implementation details}
\label{sec:supp_impl}
\label{sec:supp_classifier}
\subsection{Network and training}
\begin{figure*}[t]
  \centering
  \includegraphics[width=\textwidth]{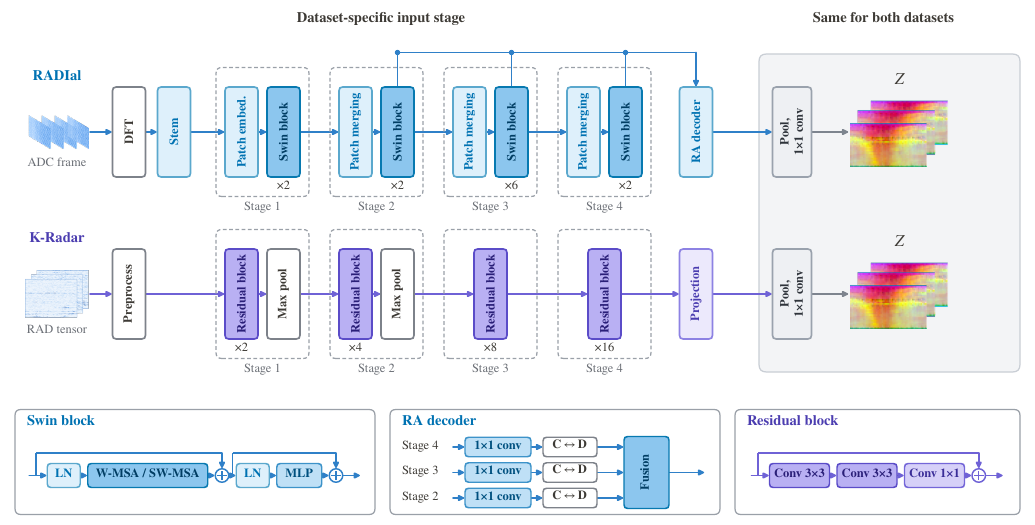}
  \caption{\textbf{Encoder architecture.} Only the input stage depends on the dataset, and both encoders end in a range--azimuth feature map that the same pooling compresses to $Z$. Blue and violet boxes are learned layers of the RADIal and K-Radar encoders, white boxes are parameter-free operations, and $\times n$ gives the number of repeated blocks. The bottom row details the repeated blocks and the RA decoder, where C$\leftrightarrow$D swaps the channel and Doppler axes.}
  \label{fig:supp_arch}
\end{figure*}

\paragraph{Overview.}
Figure~\ref{fig:supp_arch} shows the encoder of \method{} on both datasets. Since \method{} requires only a range--azimuth feature map from which $Z$ is pooled, it is not tied to a particular encoder. On RADIal, azimuth is encoded only in the phase across receivers, so we adopt the Swin backbone and range--azimuth decoder of T-FFTRadNet~\cite{giroux2023tfftradnet}, which operates on range--Doppler spectra and forms the azimuth axis in its decoder. The K-Radar tensor is already beamformed, and we adopt the standard RadarResNet backbone of RADDet~\cite{zhang2021raddet} for processed RAD tensors, which operates directly on the range--azimuth grid. This off-the-shelf backbone shows that the objectives and the query transfer to a different sensor and input representation without a dedicated encoder design. In both cases, adaptive average pooling and a $1\times1$ convolution compress the feature map to $Z$, and the heads, the objectives and the query that follow $Z$ are identical.

\paragraph{RADIal encoder.}
Each RADIal ADC frame is transformed by a fixed, unwindowed range and Doppler DFT and normalized by its complex RMS. The real and imaginary parts of the 16 receiver spectra form a $32\times512\times256$ input, to which a lightweight stem adds a learned residual, so that the I/Q spectrum of every receiver reaches the encoder unchanged. The Swin backbone uses patch size 2, embedding dimension 48, depths 2/2/6/2 and window 7. The encoder has 8.5\,M parameters and is trained from scratch. The K-Radar encoder is described in Sec.~\ref{sec:supp_kradar}.

\paragraph{Pretraining heads.}
\method{} trains one lightweight head on $Z$ per pretraining objective, whose targets and losses are specified in Sec.~\ref{sec:supp_objectives}. The \emph{semantic head} $\varphi$ ($\Lrgb$, 0.80\,M parameters) is a two-layer MLP ($16\rightarrow1024\rightarrow768$, GELU) that predicts the camera features. The \emph{geometry head} ($\Lgeo$, 0.89\,M) upsamples $Z$ to the range--azimuth grid of the encoder, applies a $1\times1$ and a $3\times3$ convolution and two residual blocks with 128 channels, and after upsampling to $256\times224$ predicts occupancy and the four layer ranges with $1\times1$ convolutions. The \emph{range--Doppler decoder} ($\Lnat$, 14\,k) resamples $Z$ to the $128\times64$ range--Doppler grid and applies two $3\times3$ convolutions with 32 channels. The \emph{RAD head} ($\Lrad$, 11\,k) is a per-cell MLP ($16\rightarrow128\rightarrow65$, GELU) that predicts 64 Doppler logits and the log energy. The query combines $\varphi$, the occupancy of the geometry head and the Doppler distribution of the RAD head.

\paragraph{Optimization.}
Pretraining uses AdamW (learning rate $10^{-4}$, weight decay 0.05) with batch size 4 for 20 epochs, a linear warm-up over 5 epochs followed by cosine decay to $10^{-6}$, gradient clipping at norm 5 and no data augmentation. \method{} is trained with five seeds and all other variants with three of them. At inference, a frame takes 4.8\,ms from ADC to $Z$ and 6.4\,ms including the query on one RTX 5090.

\paragraph{Downstream heads.}
The detection and free-space heads read only $Z$. The detection head (19\,k parameters) projects $Z$ to 32 channels with a $1\times1$ convolution, upsamples it bilinearly to the $128\times224$ detection grid of FFTRadNet~\cite{rebut2022radial}, applies two $3\times3$ convolutions with group normalization and GELU, and predicts a vehicle probability and a range--azimuth offset per cell. Following FFTRadNet, it is trained with a focal loss and an L1 regression loss with the original loss weights. The free-space head is identical except that it upsamples to $256\times224$ and predicts one logit, trained with binary cross-entropy. Free-space mIoU follows the RADIal evaluation, the per-frame IoU over 0--50\,m at a threshold of 0.5, averaged over frames.
Both are trained with Adam and a cosine schedule, with a learning rate of $10^{-3}$ for the head and $10^{-4}$ for a fine-tuned encoder, for 50 epochs on cached $Z$ with a frozen encoder and for 20 epochs when fine-tuned or trained from scratch. Label subsets are nested blocks of 20 consecutive training frames. All downstream results use the last epoch, without checkpoint selection.

\subsection{Baselines}
The label-based baselines use a development set of every fourth labeled frame of the official training recordings, which also serves to choose the readout exponents. The position prior is the fraction of development frames with a labeled vehicle within 4\,m of the cell, and prior$\times$reflectivity multiplies the ranks of the two maps. For the 5--80\,m evaluation of Sec.~\ref{sec:supp_range}, the prior is computed over the full grid. Objectness is the occupancy output of the model pretrained without the camera, with three seeds.
The point classifier is a gradient-boosted classifier with default hyperparameters trained on all radar points of the development set. It uses nine features per radar point, namely log power, ego-motion-compensated radial velocity and its magnitude, range, azimuth, elevation, the position prior, the number of radar points within 2\,m and the reflectivity map at the point. Its positives are points within 2.5\,m of a labeled vehicle. Ego speed is estimated per frame from the static radar points.
The supervised readout is a standardized logistic regression from the 16 channels of the bilinearly upsampled $Z$ to the same positives, trained per seed on the radar points of the development frames, separately for 5--50 and 5--80\,m, and the 5--80\,m readout is also used at 50--80\,m. The teacher reference projects every camera-visible LiDAR point into the teacher feature map, scores its unit feature with the prompt, keeps the maximum score per range--azimuth cell and applies a $5\times5$ maximum filter. Its cell-mean variants in Sec.~\ref{sec:supp_range} instead score the normalized mean feature of each $32\times56$ cell of $Z$, and the filled variant assigns each empty cell the largest score of its $3\times3$ neighborhood.
The RSLM-style, nearest-point, vocabulary and shuffled variants change only the visual objective of the final configuration and share its schedule and seeds.

\paragraph{Vocabulary baselines.}
Both vocabulary baselines embed 21 class names (road, sidewalk, curb, parking lot, grass, vegetation, tree, building, wall, fence, guardrail, pole, traffic sign, traffic light, truck, bus, van, motorcycle, bicycle, person and sky) with the frozen text path~\cite{barsellotti2025talk2dino} into unit anchors $W$, and compute the posterior $p(f)=\mathrm{softmax}(\bar f W^\top/\kappa)$ of a unit-normalized feature $\bar f$ with $\kappa=0.03$. The names exclude car, vehicle and automobile, so neither objective names the evaluated concept. The vocabulary-posterior variant adds the KL divergence from the teacher posterior to the radar posterior, and the hard-label variant adds the cross-entropy between the radar posterior and the teacher's most probable name. Both are added with weight 0.1.

\begin{figure*}[t]
  \centering
  \includegraphics[width=\textwidth]{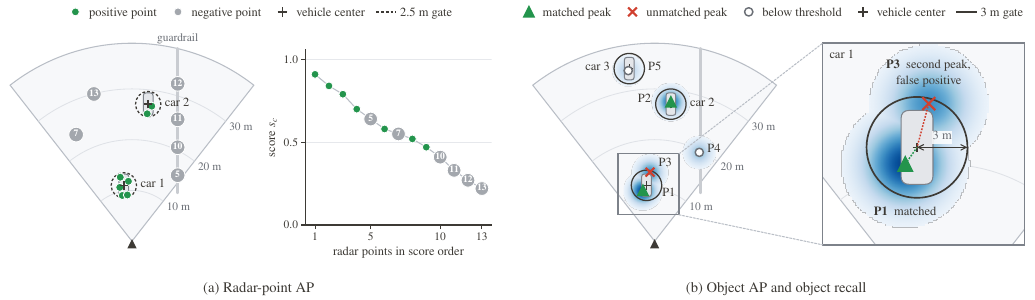}
  \caption{\textbf{Evaluation metrics.} (a)~Radar points within 2.5\,m of a labeled vehicle are positive, and radar-point AP evaluates their ranking by $s_c$. (b)~Local maxima of the factorized score are matched in score order to the nearest unmatched vehicle within 3\,m, as detailed for car 1 on the right. P3 lies in the gate of car 1, which P1 has already matched, and is a false positive. Peaks below the threshold $\tau$ count for object AP but not for object recall, so car 3, matched only by P5, is missed in object recall.}
  \label{fig:supp_metrics}
\end{figure*}
\subsection{Evaluation metrics}
\label{sec:supp_metrics}
Figure~\ref{fig:supp_metrics} illustrates the two localization metrics. Radar-point AP ranks the CFAR points of RADIal by the semantic score $s_c$ of their cell, and a point is positive if it lies within 2.5\,m of a labeled vehicle. A vehicle therefore enters with all of its points, and near vehicles, which return many points, weigh more than distant ones. Object AP ranks the $9\times9$ local maxima of the factorized score and matches each, in this order, to the nearest still unmatched vehicle within 3\,m. Each vehicle counts once, so a second peak on a matched vehicle is a false positive, like a peak on clutter. Both APs pool the points or peaks of all test frames. Object recall is the fraction of vehicles matched by a peak above the threshold $\tau$ at which the test split contains one false positive per frame, and a vehicle without such a peak counts as missed.

\paragraph{Radius sensitivity.}
The comparison does not depend on the 2.5\,m radius that defines positive radar points. With radii of 1.5, 2.5 and 4.0\,m, \method{} reaches a radar-point AP of 0.81, 0.85 and 0.84, ahead of the point classifier (0.80, 0.82 and 0.80) and prior$\times$reflectivity (0.65, 0.68 and 0.66) at every radius.

\section{Localization by range}
\label{sec:supp_range}
\begin{table*}[t]
  \centering
  \small
  \setlength{\tabcolsep}{3pt}
  \begin{adjustbox}{max width=\textwidth}
  \begin{tabular}{lccccccccc}
    \toprule
    & \multicolumn{3}{c}{5--50\,m} & \multicolumn{3}{c}{50--80\,m} & \multicolumn{3}{c}{5--80\,m} \\
    \cmidrule(lr){2-4}\cmidrule(lr){5-7}\cmidrule(lr){8-10}
    Method & \shortstack{Point\\AP} & \shortstack{Object\\recall} & \shortstack{Object\\AP} & \shortstack{Point\\AP} & \shortstack{Object\\recall} & \shortstack{Object\\AP} & \shortstack{Point\\AP} & \shortstack{Object\\recall} & \shortstack{Object\\AP} \\
    \midrule
    \multicolumn{10}{l}{\emph{Language-free baselines}} \\
    Reflectivity & 0.07 & 0.15 & 0.08 & 0.63 & 0.92 & 0.64 & 0.10 & 0.09 & 0.11 \\
    Objectness & 0.20\sd{0.01} & 0.73\sd{0.03} & 0.55\sd{0.02} & 0.52\sd{0.03} & \textbf{0.96}\sd{0.00} & 0.83\sd{0.04} & 0.25\sd{0.01} & 0.67\sd{0.02} & 0.61\sd{0.05} \\
    Position prior$^\ast$ & 0.55 & 0.04 & 0.00 & 0.70 & 0.14 & 0.02 & 0.60 & 0.07 & 0.01 \\
    Prior$\times$reflectivity$^\ast$ & 0.68 & 0.87 & 0.68 & 0.80 & 0.87 & 0.66 & 0.70 & 0.77 & 0.66 \\
    Point classifier$^\ast$ & 0.82 & -- & -- & \textbf{0.97} & -- & -- & \textbf{0.90} & -- & -- \\
    \midrule
    \multicolumn{10}{l}{\emph{Text query, radar only}} \\
    Shuffled pairing & 0.21\sd{0.03} & 0.04\sd{0.01} & 0.03\sd{0.00} & 0.35\sd{0.03} & 0.02\sd{0.00} & 0.02\sd{0.00} & 0.23\sd{0.03} & 0.02\sd{0.01} & 0.02\sd{0.00} \\
    RSLM-style & 0.49\sd{0.11} & 0.29\sd{0.37} & 0.17\sd{0.21} & 0.60\sd{0.12} & 0.20\sd{0.27} & 0.10\sd{0.12} & 0.53\sd{0.11} & 0.16\sd{0.24} & 0.13\sd{0.16} \\
    \rowcolor{ourrow}\textbf{\method{}} & \textbf{0.85}\sd{0.04} & \textbf{0.96}\sd{0.01} & \textbf{0.84}\sd{0.03} & 0.89\sd{0.03} & 0.95\sd{0.00} & \textbf{0.85}\sd{0.02} & 0.86\sd{0.04} & \textbf{0.93}\sd{0.01} & \textbf{0.84}\sd{0.03} \\
    \quad nearest-point target & $-$0.02\sd{0.02} & $-$0.01\sd{0.01} & $-$0.03\sd{0.01} & $-$0.02\sd{0.01} & $-$0.01\sd{0.00} & $-$0.03\sd{0.01} & $-$0.02\sd{0.02} & $-$0.01\sd{0.00} & $-$0.02\sd{0.01} \\
    \quad + vocab.\ posterior & $+$0.00\sd{0.05} & $-$0.01\sd{0.02} & $-$0.02\sd{0.05} & $-$0.02\sd{0.01} & $-$0.02\sd{0.01} & $-$0.02\sd{0.01} & $-$0.01\sd{0.03} & $-$0.02\sd{0.02} & $-$0.01\sd{0.04} \\
    \quad + hard labels & $+$0.01\sd{0.04} & $-$0.01\sd{0.03} & $-$0.03\sd{0.04} & $-$0.02\sd{0.02} & $-$0.03\sd{0.03} & $-$0.03\sd{0.03} & $+$0.00\sd{0.03} & $-$0.02\sd{0.03} & $-$0.02\sd{0.03} \\
    \midrule
    \multicolumn{10}{l}{\emph{References}} \\
    Supervised readout$^\ast$ & 0.85\sd{0.04} & 0.62\sd{0.13} & 0.39\sd{0.14} & 0.92\sd{0.02} & 0.88\sd{0.04} & 0.72\sd{0.09} & 0.88\sd{0.03} & 0.48\sd{0.15} & 0.38\sd{0.15} \\
    Teacher$^\dagger$ & 0.85 & 0.98 & 0.78 & 0.89 & 0.99 & 0.71 & 0.85 & 0.99 & 0.70 \\
    \quad cell mean, filled & 0.91 & 0.81 & 0.32 & 0.93 & 0.87 & 0.43 & 0.92 & 0.57 & 0.36 \\
    \quad cell mean, not filled & 0.66 & 0.96 & 0.70 & 0.60 & 0.96 & 0.62 & 0.59 & 0.90 & 0.64 \\
    \bottomrule
  \end{tabular}
  \end{adjustbox}
  \caption{\textbf{Localizing \car{} by range}. The 5--50\,m columns repeat Table~\ref{tab:main}. The operating point of one false positive per frame is set separately for each range band. Bold marks the best value, references excluded. $^\ast$Uses vehicle labels. $^\dagger$Uses camera and LiDAR at test time. Indented rows under \method{} give the change relative to \method{} on the same three seeds, and those under the teacher its cell-mean variants (Sec.~\ref{sec:supp_classifier}).}
  \label{tab:supp_range}
\end{table*}
Over the full range of 5--80\,m (Table~\ref{tab:supp_range}), \method{} keeps the highest object recall and object AP among the radar-only methods, while the point classifier, which adds motion and position, leads in point AP. This gap arises at 50--80\,m, where 21\% of the radar points lie on vehicles and vehicles dominate the strong returns, so that reflectivity alone reaches 0.63 radar-point AP and 0.92 object recall. \method{} itself holds its accuracy at long range, with 0.95 object recall and 0.85 object AP at 50--80\,m, and its object AP exceeds that of the camera teacher by 0.14 at 50--80\,m and over 5--80\,m.

\section{K-Radar}
\label{sec:supp_kradar}
\paragraph{Data and split.}
We use the range--azimuth--Doppler projection of the K-Radar~\cite{paek2022kradar} RADE tensor (log power). Pretraining uses seven clear daytime sequences (5, 9, 12, 14, 16, 19 and 20), and sequence 17 serves for validation. Sequences 10, 11, 15 and 18 form the clear test set. The night and adverse-weather sequences of the highway and urban scenes, which have clear-day test references, are used for testing only, sampled at every fifth frame.

\paragraph{Encoder and training.}
Objectives, targets and the query are those of \method{}, except that the query omits the motion factor. Only the encoder, the visibility rule of the LiDAR bridge and the training schedule change. The RAD tensor, with the median of each range bin subtracted and the per-cell maximum and mean over Doppler appended, enters RadarResNet (7.2\,M parameters, Fig.~\ref{fig:supp_arch}). To suppress LiDAR points that are occluded in the camera view, the LiDAR bridge keeps a projected point only if its depth lies within 2\,m of the minimum depth in its $20\times20$ pixel block. Models are trained for 48 epochs with three seeds.

\paragraph{Evaluation.}
Positives are radar-visible sedans at 5--50\,m, trucks are ignored for \car{}, and detections are $9\times9$ peaks. A peak matches, in score order, the nearest unmatched vehicle whose box footprint lies within 1.5\,m, and further peaks on a matched vehicle are false positives. The operating point of one false positive per frame is fixed on the clear test sequences. Object AP is averaged over the three seeds, and hit rates use their mean map. The camera teacher is evaluated on the same frames with its own clear-day threshold.

\begin{figure*}[t]
  \centering
  \includegraphics[width=\textwidth]{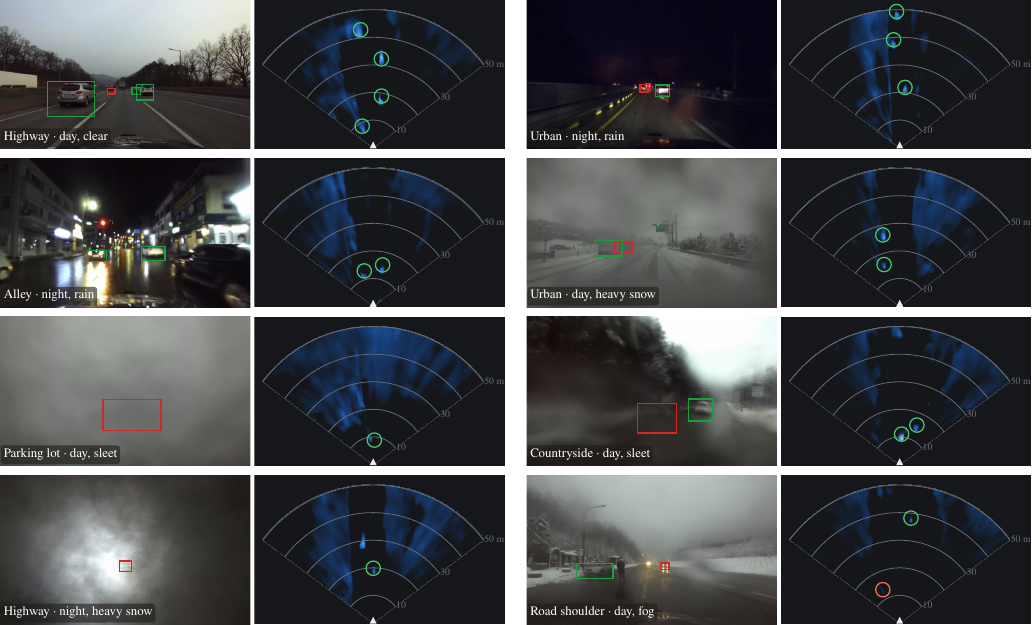}
  \caption{\textbf{K-Radar localization across scenes and weather}. Each pair shows the camera image with the annotated vehicles and the radar map of \method{} for \car{}, the factorized score averaged over three seeds. Camera boxes and radar circles mark whether the camera teacher and \method{}, respectively, find a vehicle, green for a hit and red for a miss.}
  \label{fig:supp_kradar_qual}
\end{figure*}

\paragraph{Results.}
On clear days, \method{} reaches an object AP of 0.42$\pm$0.02 on highways and 0.24$\pm$0.03 in urban scenes, against 0.40 and 0.46 for the camera teacher, and radar power, prior$\times$power and shuffled pairing stay at or below 0.13. The teacher keeps the higher clear-day hit rate (Table~\ref{tab:supp_kradar}), most clearly in urban scenes, whose frames contain more and more closely spaced vehicles (2.1 vs.\ 1.5 per frame, 16\% vs.\ 6\% with another vehicle within 5\,m). In adverse weather, at the fixed clear-day operating point, \method{} keeps 75\% of its clear-day hit rate, against 31\% for the teacher, and on the highway in sleet and heavy snow, where the teacher's hit rate drops to 0.16 or below, \method{} exceeds it. Restricted to daytime, where illumination does not change, \method{} keeps 97\% of its clear-day hit rate, against 29\% for the teacher. Figure~\ref{fig:supp_kradar_qual} shows selected test frames across scenes and weather.

\begin{table}[h]
  \centering
  \small
  \setlength{\tabcolsep}{4pt}
  \begin{tabular}{lccc}
    \toprule
    Weather & Vehicles & Teacher$^\dagger$ & \method{} \\
    \midrule
    \multicolumn{4}{l}{\emph{Highway, daytime}} \\
    Clear & 714 & 0.86 & 0.63 \\
    Sleet & 115 & 0.00 & \textbf{0.81} \\
    \midrule
    \multicolumn{4}{l}{\emph{Highway, nighttime}} \\
    Clear & 15 & 0.73 & 0.20 \\
    Light snow & 100 & 0.55 & 0.30 \\
    Heavy snow & 65 & 0.00 & \textbf{0.19} \\
    Sleet & 161 & 0.16 & \textbf{0.37} \\
    \midrule
    \multicolumn{4}{l}{\emph{Urban, daytime}} \\
    Clear & 493 & 0.96 & 0.45 \\
    Light snow & 211 & 0.39 & 0.37 \\
    Heavy snow & 357 & 0.45 & 0.36 \\
    \midrule
    \multicolumn{4}{l}{\emph{Urban, nighttime}} \\
    Clear & 186 & 0.65 & 0.39 \\
    Rain & 754 & 0.49 & 0.43 \\
    \midrule
    Adverse-weather retention & & 0.31 & \textbf{0.75} \\
    \bottomrule
  \end{tabular}
  \caption{\textbf{K-Radar across weather}. Bold marks conditions where \method{} exceeds the teacher. Adverse-weather retention is the hit rate relative to the clear day of the same scene, averaged over the rain, sleet and snow conditions. $^\dagger$Uses camera and LiDAR at test time.}
  \label{tab:supp_kradar}
\end{table}

\section{Regions without image supervision}
\label{sec:supp_regions}
\label{sec:supp_outside}

\subsection{Training without image targets in a region}
\begin{table}[h]
  \centering
  \small
  \setlength{\tabcolsep}{3pt}
  \begin{adjustbox}{max width=\columnwidth}
  \begin{tabular}{llcccc}
    \toprule
    & & \multicolumn{2}{c}{Object recall} & \multicolumn{2}{c}{Point AP} \\
    \cmidrule(lr){3-4}\cmidrule(lr){5-6}
    Azimuth & Range & Withheld & All & Withheld & All \\
    \midrule
    $+8^\circ$ to $+22^\circ$ & all & 0.91\sd{0.02} & 0.90\sd{0.03} & 0.45\sd{0.14} & 0.51\sd{0.12} \\
    $+18^\circ$ to edge & all & 0.78\sd{0.11} & 0.69\sd{0.12} & 0.43\sd{0.21} & 0.38\sd{0.17} \\
    all & 20--30\,m & 0.84\sd{0.06} & 0.85\sd{0.06} & 0.61\sd{0.15} & 0.61\sd{0.09} \\
    \bottomrule
  \end{tabular}
  \end{adjustbox}
  \caption{\textbf{Training without image targets in a region}. Metrics are computed inside the withheld region, and edge is the border of the camera's view.}
  \label{tab:supp_regions}
\end{table}
\method{} receives image targets only for surfaces that both the camera and the LiDAR observe (Sec.~\ref{sec:bridge}), but the targets need not cover every radar region. When they are withheld from an azimuth sector or a range band throughout training, vehicle recall inside the region stays at the level of full supervision (0.91 vs.\ 0.90 and 0.84 vs.\ 0.85, Table~\ref{tab:supp_regions}), and withholding the outermost sector, from $+18^\circ$ to the camera edge, yields 0.78 vs.\ 0.69. Outside the withheld region, the masked models match the fully supervised ones.

The models of Table~\ref{tab:supp_regions} use the pretraining configuration preceding the final one, with a semantic head of hidden width 128, the nearest-point target and no RAD objective, and masked and unmasked models differ only in the withheld region.

\subsection{Outside the camera's field of view}
Beyond about $-26^\circ$ and $+30^\circ$ in azimuth, no image supervision exists. There, local maxima of the \car{} map match car-sized LiDAR clusters with a precision of 0.16$\pm$0.03, against 0.43 inside the camera's view and 0.08$\pm$0.01 for shuffled pairing outside it. Since withholding supervision inside the view does not reduce recall (Table~\ref{tab:supp_regions}), the drop is consistent with the radar's coarser resolution at wide angles rather than with missing supervision.

\begin{figure*}[t]
  \centering
  \includegraphics[width=0.92\textwidth]{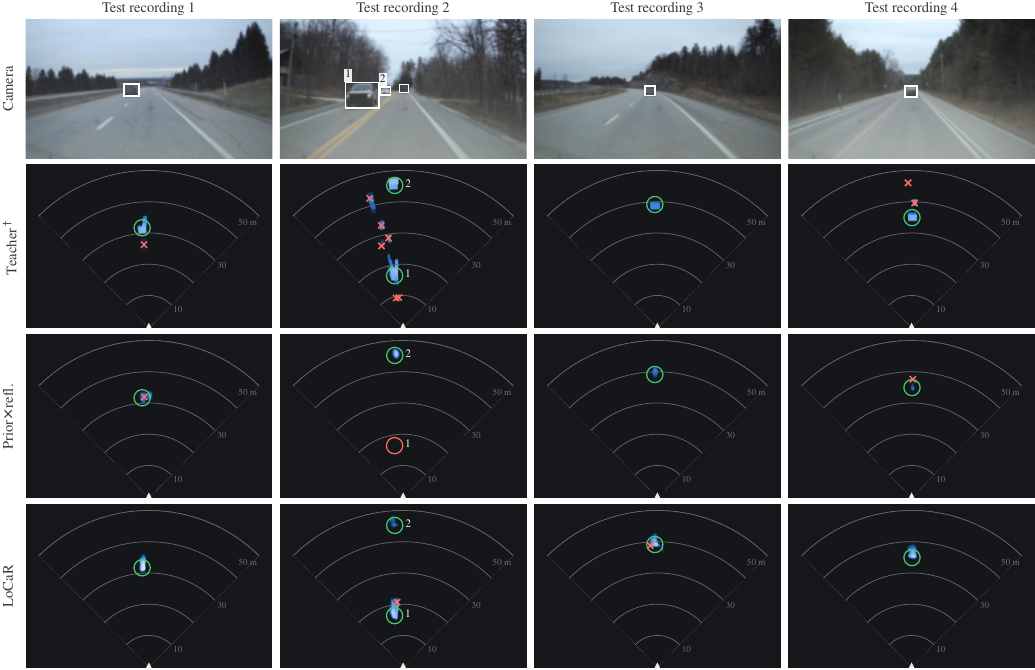}
  \caption{\textbf{Uncurated test frames}. Each column shows, for one test recording, the temporally middle frame with a labeled vehicle at 5--50\,m, chosen from the labels alone. The teacher row projects the scored LiDAR points onto the radar grid, the prior$\times$reflectivity row shows the label-based baseline, and the \method{} row shows the factorized score of \car{}. Rings mark labeled vehicles, green if found and red if missed, and crosses mark false-positive peaks. Numbers link camera boxes to rings. $^\dagger$Uses camera and LiDAR at test time.}
  \label{fig:supp_uncurated}
\end{figure*}

\section{Pretraining targets and query}
\label{sec:supp_objectives}
\subsection{Radar-native targets}
\label{sec:supp_native}
\paragraph{Range--Doppler.}
The target is, for each of 128 range bins, the 64-bin Doppler distribution and the log energy of a Hamming-windowed range--Doppler spectrum computed from the same ADC frame. $\Lnat$ is the soft-target cross-entropy minus the target entropy (a KL divergence) over range bins with sufficient energy and a distinct Doppler peak, plus $0.1\times$ a smooth-$\ell_1$ loss on log energy.

\paragraph{Range--azimuth--Doppler.}
The RADIal radar multiplexes its 12 transmitters in Doppler (DDMA), so the Doppler bin at which a target is acquired is ambiguous. The range--Doppler spectrum is therefore beamformed into azimuth with the provider's calibration table separately for each hypothesis of this acquisition Doppler. Under the correct hypothesis, all transmitters add coherently in the cell of a target, whereas under a wrong one only those whose shifted Doppler slots stay occupied do. The Doppler profile of a moving object is therefore a comb of hypotheses 1.78\,m/s apart whose envelope peaks at its radial velocity. The power is pooled to the $32\times56$ cells of $Z$ and 64 Doppler bins, and the target of each cell is its normalized Doppler distribution and its log energy relative to the frame median. Cells with low energy or a flat Doppler profile are excluded. The loss $\Lrad$ is the KL divergence between the predicted and target Doppler distributions plus $0.1\times$ a smooth-$\ell_1$ loss on log energy, averaged over the remaining cells.

\subsection{LiDAR geometry targets}
From the synchronized LiDAR scan we build fixed polar targets on a $256\times224$ range--azimuth grid, namely occupancy (free / occupied / unknown) and, for four height layers (ground, low, middle, high), the range of the nearest hit. $\Lgeo$ combines a masked, class-balanced binary cross-entropy on occupancy with $0.05\times$ a masked soft-argmax smooth-$\ell_1$ loss on the layer ranges. Unknown cells are ignored, never treated as negatives.

\subsection{Feature distillation}
The teacher is a frozen DINOv2~\cite{oquab2024dinov2} ViT-B/14 with registers~\cite{darcet2024registers}, whose final-layer patch tokens for an $896\times504$ image form a $768\times36\times64$ feature map. The teacher feature $t_p$ is bilinearly sampled from these tokens at $u_p$ and normalized to unit length.
A cell of $Z$ spans 3.2\,m in range and $1.6^\circ$ in azimuth, and 22\% of occupied cells contain more than one semantic class, which motivates the cell-mean target. The prediction $\hat f_i=\varphi(Z(q_i))$ is read at the grid position $q_i$ of the nearest point of $\mathcal{P}_i$, where $Z$ is bilinearly sampled.
$\Lrgb$ is averaged over the sampled cells of each frame and then over frames.

\paragraph{Correspondence sampling.}
The z-buffer keeps, in each non-overlapping $4\times4$ pixel block of the $1920\times1080$ image, the projected points within 0.5\,m of the nearest camera depth. A LiDAR--camera correspondence additionally requires a camera--LiDAR time offset of at most 20\,ms. Per frame we sample $K=128$ cells of $Z$ that contain at least one valid point.

\subsection{Factorized score}
Prompts are the class names themselves without a template, embedded by CLIP ViT-B/16 and the released Talk2DINO projection. The exponents $\alpha=0.1$ and $\beta=0.5$ (from $\{1,0.5,0.25,0.1\}$) are the only readout parameters chosen on the development set. Doppler bin velocities follow a circular code-to-velocity mapping (9.00 codes per m/s, unambiguous within $\pm14.2$\,m/s) that we estimate from unlabeled LiDAR geometry tracked over consecutive frames. The threshold $v<0$ of ``approaching'' follows from the sign convention and is not tuned. All factors are bilinearly upsampled to the $256\times224$ range--azimuth grid.

\section{Ablations}
\label{sec:supp_ablations}
The following ablations vary the weights of the pretraining objectives and the size of $Z$, each from the final configuration.

\subsection{Loss weights}
Table~\ref{tab:supp_lambda} changes one loss weight at a time. Object recall of \car{} stays between 0.93 and 0.96 in all settings. Lowering the visual weight to $\lambda_{\mathrm{RGB}}=0.03$ reduces the radar-point and object AP to 0.80 and 0.78, whereas raising it to 0.3 performs on par with the final weights. The radar-native weight mainly affects motion. At $\lambda_{\mathrm{RAD}}=0.1$, the sign agreement of the predicted Doppler drops to 0.81 and varies strongly across seeds. At $\lambda_{\mathrm{RAD}}=1.0$, it rises to 0.99, while the approaching-car AP falls from 0.46 to 0.34.
\begin{table}[h]
  \centering
  \small
  \setlength{\tabcolsep}{2.5pt}
  \begin{adjustbox}{max width=\columnwidth}
  \begin{tabular}{ccccccc}
    \toprule
    & & \multicolumn{3}{c}{\car{}} & \multicolumn{2}{c}{Motion} \\
    \cmidrule(lr){3-5}\cmidrule(lr){6-7}
    $\lambda_{\mathrm{RGB}}$ & $\lambda_{\mathrm{RAD}}$ & Point AP & Recall & Obj.\ AP & Appr.\ AP & Sign \\
    \midrule
    \rowcolor{ourrow}0.1 & 0.3 & 0.87\sd{0.01} & 0.95\sd{0.01} & 0.86\sd{0.02} & 0.46\sd{0.04} & 0.97\sd{0.03} \\
    \textbf{0.03} & 0.3 & 0.80\sd{0.06} & 0.96\sd{0.01} & 0.78\sd{0.06} & 0.38\sd{0.02} & 0.97\sd{0.02} \\
    \textbf{0.3} & 0.3 & 0.90\sd{0.03} & 0.94\sd{0.01} & 0.84\sd{0.02} & 0.46\sd{0.10} & 0.96\sd{0.02} \\
    0.1 & \textbf{0.1} & 0.89\sd{0.04} & 0.96\sd{0.01} & 0.86\sd{0.04} & 0.33\sd{0.17} & 0.81\sd{0.13} \\
    0.1 & \textbf{1.0} & 0.85\sd{0.02} & 0.93\sd{0.01} & 0.83\sd{0.02} & 0.34\sd{0.05} & 0.99\sd{0.00} \\
    \bottomrule
  \end{tabular}
  \end{adjustbox}
  \caption{\textbf{Loss weights}, changed one at a time from the final values (shaded), with the changed weight in bold, mean$\pm$std over three seeds. Recall is object recall, and Appr.\ AP is the object AP of ``approaching car''. Sign is the fraction of tracked moving vehicles whose most probable predicted radial velocity has the sign of their range rate. The shaded row uses three of the five seeds of the main results.}
  \label{tab:supp_lambda}
\end{table}

\subsection{Size of \texorpdfstring{$Z$}{Z}}
Table~\ref{tab:supp_zsize} varies the channels and the grid of $Z$. With four or eight channels, the radar-point AP drops to 0.47 and 0.56, and the coarser $16\times28$ grid lowers object recall and object AP to 0.87 and 0.74. Grids four and sixteen times larger change both APs by at most 0.01. The default of 56\,KiB per frame thus retains nearly all of the performance of representations up to 16 times larger.
\begin{table}[h]
  \centering
  \small
  \setlength{\tabcolsep}{3.5pt}
  \begin{tabular}{lcccc}
    \toprule
    Shape of $Z$ & Size & Point AP & Object recall & Object AP \\
    \midrule
    \multicolumn{5}{l}{\emph{Channels}} \\
    $\mathbf{4}{\times}32{\times}56$ & 14\,KiB & 0.47 & 0.73 & 0.47 \\
    $\mathbf{8}{\times}32{\times}56$ & 28\,KiB & 0.56 & 0.93 & 0.56 \\
    \rowcolor{ourrow}$\mathbf{16}{\times}32{\times}56$ & 56\,KiB & 0.89 & 0.95 & 0.87 \\
    $\mathbf{32}{\times}32{\times}56$ & 112\,KiB & 0.93 & 0.96 & 0.88 \\
    \midrule
    \multicolumn{5}{l}{\emph{Grid}} \\
    $16{\times}\mathbf{16}{\times}\mathbf{28}$ & 14\,KiB & 0.87 & 0.87 & 0.74 \\
    \rowcolor{ourrow}$16{\times}\mathbf{32}{\times}\mathbf{56}$ & 56\,KiB & 0.89 & 0.95 & 0.87 \\
    $16{\times}\mathbf{64}{\times}\mathbf{112}$ & 224\,KiB & 0.88 & 0.96 & 0.87 \\
    $16{\times}\mathbf{128}{\times}\mathbf{224}$ & 896\,KiB & 0.89 & 0.97 & 0.86 \\
    \bottomrule
  \end{tabular}
  \caption{\textbf{Size of $Z$}, single seed. Only the shape of $Z$ changes from the final configuration. Shapes are channels$\times$range$\times$azimuth with the varied dimensions in bold, size is the storage per frame in fp16, and shaded rows give the default size.}
  \label{tab:supp_zsize}
\end{table}

\begin{figure}[!ht]
  \centering
  \includegraphics[width=\columnwidth]{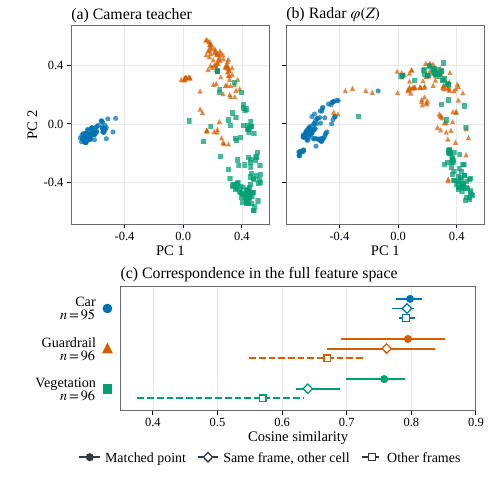}
  \caption{\textbf{Camera--radar feature space.} (a,b) Projection onto the first two principal components (PC 1, PC 2) of the camera features at shared LiDAR-linked points, used for both modalities. (c) Cosine similarity in the full feature space. For each radar sample, we report the cosine to its matched teacher feature and the mean cosine to same-class teacher features from other cells of $Z$ in the same frame or from other sampled frames. Markers and bars show medians and interquartile ranges.}
  \label{fig:supp_feature_correspondence}
\end{figure}

\begin{figure*}[t]
  \centering
  \includegraphics[width=0.92\textwidth]{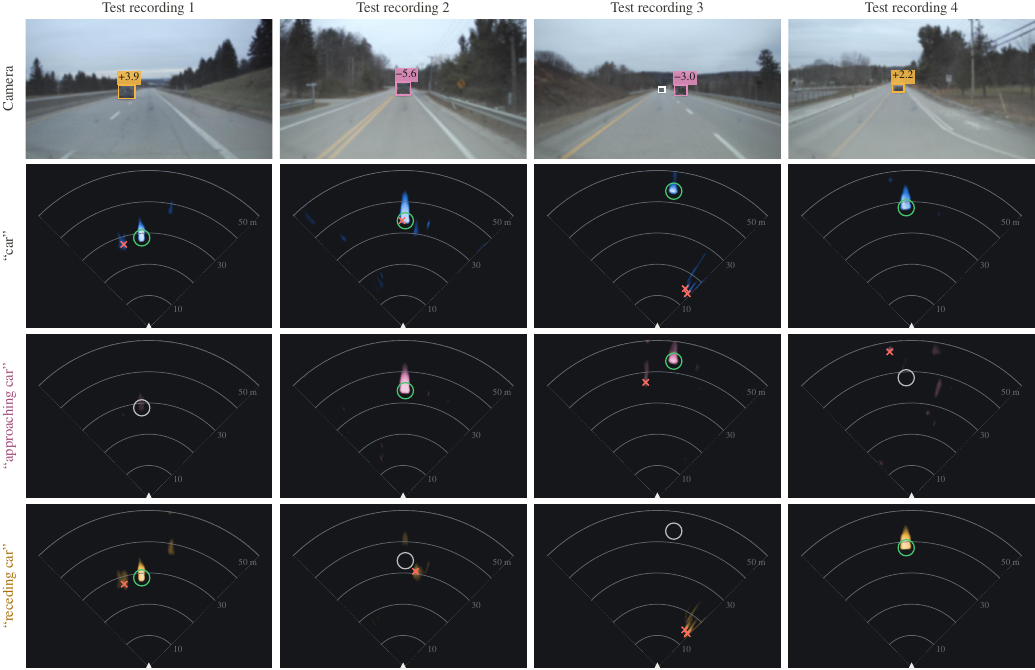}
  \caption{\textbf{Motion-qualified queries}. Each column shows, for one test recording, the temporally middle frame with a vehicle tracked at a radial speed of 2\,m/s or more, with approaching and receding vehicles balanced across recordings. Rings mark the positives of each query, green if found and red if missed, and gray marks vehicles that are not positives of the query. Crosses mark false-positive peaks. Camera boxes are purple for approaching and amber for receding vehicles, with their tracked range rate in m/s.}
  \label{fig:supp_motion}
\end{figure*}

\section{Additional results}
\label{sec:supp_more}

\subsection{Localizing \car{}}
The following results examine the \car{} query of Table~\ref{tab:main} per test recording, in combination with a label-based point classifier and on uncurated frames.

\paragraph{Per recording.}
\method{} matches or exceeds prior$\times$reflectivity in each of the four test recordings (Table~\ref{tab:supp_rec}), and its margin is largest where prior$\times$reflectivity is weakest (0.79 vs.\ 0.43 and 0.67 vs.\ 0.49).
\begin{table}[h]
  \centering
  \small
  \begin{tabular}{@{}lrcc@{}}
    \toprule
    Test recording & Frames & Prior$\times$reflectivity & \method{} \\
    \midrule
    1 & 133 & 0.94 & 0.97\sd{0.01} \\
    2 & 291 & 0.43 & 0.79\sd{0.05} \\
    3 & 321 & 0.49 & 0.67\sd{0.09} \\
    4 & 290 & 0.96 & 0.96\sd{0.02} \\
    \bottomrule
  \end{tabular}
  \caption{\textbf{Radar-point AP of \car{} per test recording}, mean$\pm$std over five seeds.}
  \label{tab:supp_rec}
\end{table}

\paragraph{Complementarity.}
Adding the \car{} score of \method{} as a tenth feature raises the point AP of the point classifier from 0.82 to 0.93, whereas adding objectness raises it only to 0.85, with a standard deviation below 0.005 over three seeds. The query therefore carries vehicle evidence that neither the non-semantic point features nor occupancy provide.

\paragraph{Uncurated frames.}
Figure~\ref{fig:supp_uncurated} shows one uncurated frame of each test recording.

\subsection{Other concepts}
\label{sec:supp_words}
Table~\ref{tab:concepts} queries other concepts against segmentation pseudo labels. Rarer classes each cover at most 2\% of the labeled radar points. For them, the teacher reaches 0.33 radar-point AP on people and traffic signs, 0.25 on poles and 0.22 on trucks, whereas the radar query stays at 0.003, 0.02, 0.05 and 0.03. These objects are small or thin relative to a cell of $Z$, and the LiDAR bridge concentrates on surfaces that return both LiDAR and radar energy (Sec.~\ref{sec:bridge}).

\paragraph{Camera--radar feature space.}
Figure~\ref{fig:supp_feature_correspondence} compares the similarity of each radar semantic feature to the teacher feature of the same point with its similarity to other teacher features of its class. In the full feature space, the median paired gain in cosine of a radar feature to its matched teacher feature over same-class features in other cells of the same frame is 0.10 for vegetation, 0.02 for guardrails and 0.01 for cars. For guardrails, the median paired difference between the same-frame and cross-frame controls is larger (0.08), so part of the guardrail similarity reflects shared scene context.

\subsection{Motion}
The following results examine the motion factor of Table~\ref{tab:motion} for its Doppler accuracy, against the Doppler of the provider's point cloud and in motion-qualified queries.

\paragraph{Doppler accuracy.}
At the 146 tracked moving vehicles, the most probable velocity of the Doppler distribution predicted from $Z$ has the sign of the tracked range rate in 0.96$\pm$0.02 of cases (five seeds).

\paragraph{Point-cloud baseline.}
A point-cloud baseline keeps the car score and the occupancy of \method{} but takes $P_i(V)$ from the Doppler of the provider's radar points in the cell (power-weighted fraction in $V$). It reaches 0.43$\pm$0.04 ``approaching car'' object AP, against 0.42$\pm$0.06 for the motion factor predicted from $Z$.

\paragraph{Motion queries.}
Figure~\ref{fig:supp_motion} shows the motion-qualified queries on test frames with a moving vehicle.

Together, these results show that the motion factor predicted from the 56\,KiB representation $Z$ matches the Doppler of the full radar point cloud for approaching-car localization (0.42 vs.\ 0.43 object AP).

\subsection{Label efficiency}
Table~\ref{tab:supp_labeleff} lists the values of Fig.~\ref{fig:labeleff} together with the free-space results for a frozen encoder. With 5\% of the labels, the free-space head on the frozen $Z$ reaches 0.74 mIoU, the level of FFTRadNet trained with all labels (74.0\% in Table~\ref{tab:detection}), and it exceeds the representation pretrained with shuffled pairing by 0.04 to 0.05 at every label fraction.
\begin{table}[h]
  \centering
  \small
  \setlength{\tabcolsep}{3pt}
  \begin{adjustbox}{max width=\columnwidth}
  \begin{tabular}{@{}lccccc@{}}
    \toprule
    Labels & 5\% & 10\% & 25\% & 50\% & 100\% \\
    \midrule
    \multicolumn{6}{@{}l}{\emph{Detection AP (IoU 0.2)}} \\
    Scratch & 0.27\sd{0.03} & 0.44\sd{0.02} & 0.87\sd{0.01} & 0.92\sd{0.01} & 0.94\sd{0.00} \\
    \method{}, fine-tuned & 0.75\sd{0.12} & 0.89\sd{0.05} & 0.94\sd{0.01} & 0.96\sd{0.01} & 0.97\sd{0.00} \\
    N+G, frozen & 0.30\sd{0.04} & 0.44\sd{0.04} & 0.52\sd{0.01} & 0.66\sd{0.02} & 0.72\sd{0.02} \\
    \method{}, frozen & 0.50\sd{0.03} & 0.63\sd{0.05} & 0.75\sd{0.02} & 0.81\sd{0.02} & 0.85\sd{0.02} \\
    \midrule
    \multicolumn{6}{@{}l}{\emph{Free-space mIoU, frozen encoder}} \\
    Shuffled pairing & 0.69\sd{0.01} & 0.71\sd{0.01} & 0.72\sd{0.01} & 0.73\sd{0.01} & 0.74\sd{0.01} \\
    \method{} & 0.74\sd{0.01} & 0.76\sd{0.01} & 0.76\sd{0.01} & 0.77\sd{0.01} & 0.78\sd{0.01} \\
    \bottomrule
  \end{tabular}
  \end{adjustbox}
  \caption{\textbf{Label efficiency}, mean$\pm$std over three seeds. N+G is pretrained without the camera.}
  \label{tab:supp_labeleff}
\end{table}

\end{document}